%% file: prodigi-paper.tex
\documentclass[11pt,letterpaper]{article}
\usepackage{proception}
\usepackage{fvextra,tikz,pgfplots,needspace,amssymb}
\usepackage[Export]{adjustbox}
\usepackage[skins]{tcolorbox}
\newcommand{\LoopImg}{\includegraphics}\newcommand{\LoopAdj}{\adjincludegraphics}
\usetikzlibrary{arrows.meta,calc,positioning,patterns}
\pgfplotsset{compat=1.18}
\previewfalse
\renewcommand{\ReportTitle}{ProDigi}
\renewcommand{\ReportSubtitle}{Towards Generalized Dexterous Manipulation \\with Agentic Policies}
\renewcommand{\Folio}{\fancyfoot[L]{}\fancyfoot[R]{\Meta{\thepage}}}\Folio
\newcommand{\AuthStar}{\texorpdfstring{\textcolor{Rust}{$^{*}$}}{*}}
\newcommand{\AuthGap}{\texorpdfstring{\hspace{2.4pt}}{}}
\renewcommand{\ReportAuthors}{Sooyoung Kim\AuthStar, Nicolas Dickenmann\AuthStar, Sai Haneesh Allu\AuthStar, Daniel Wu,\AuthGap{} Jack Xu,\AuthGap{} Ankit Goyal}
\renewcommand{\ReportDate}{}
\renewcommand{\ReportLinks}{}
\makeatletter\patchcmd{\ReportHeading}{\ReportAuthors\hfill\normalfont\sffamily\small\ReportDate\par}{\mdseries\ReportAuthors\par}{}{\@latex@error{ReportHeading patch failed}{}}\patchcmd{\ReportHeading}{\selectfont\ReportSubtitle}{\selectfont\bfseries\ReportSubtitle}{}{\@latex@error{ReportHeading subtitle patch failed}{}}\makeatother
\renewcommand{\ReportAffiliation}{Proception AI\qquad\AuthStar Equal contribution}

\newif\ifbars
\ifdefined\UseBars\barstrue\fi
\definecolor{Stone}{HTML}{A9A39B}
\definecolor{Track}{HTML}{E9E8E4}
\definecolor{Peach}{HTML}{FBE7D9}
\definecolor{PeachEdge}{HTML}{E6BDA9}
\definecolor{Teal}{HTML}{026261}
\definecolor{TealLow}{HTML}{E4E7E4}
\titleformat{\subsubsection}{\sffamily\bfseries\fontsize{11}{13.5}\selectfont}{}{0pt}{}
\titlespacing*{\subsubsection}{0pt}{9pt plus 2pt}{1.5pt}
\titlespacing*{\section}{0pt}{24pt plus 4pt}{3pt}
\titlespacing*{\subsection}{0pt}{16pt plus 3pt}{2pt}
\newcommand{\Pone}{Proception~1}
\newcommand{\Dex}{\mbox{RoboLab-Dex}}
\newcommand{\Robo}{\mbox{RoboLab-120}}
\newcommand{\Hd}[1]{\textsf{\textbf{#1}}}
\newcommand{\Sub}[1]{{\footnotesize\color{Soft}#1}}
\newcommand{\Note}[1]{\par\vspace{3pt}{\footnotesize\sffamily\color{Soft}#1\par}}
\newcommand{\Code}[1]{{\small\ttfamily #1}}
\newlength{\BarLen}
\newcommand{\BarOn}[2][Stone]{\makebox[\BarLen][l]{\rlap{\color{Track}\rule{\BarLen}{6.5pt}}\color{#1}\rule{#2\BarLen}{6.5pt}}}

\newcolumntype{B}{l}
\newcommand{\RateBar}[2][Stone]{\makebox[\BarLen][l]{\rlap{\color{Track}\rule{\BarLen}{6.5pt}}\color{#1}\rule{#2\BarLen}{6.5pt}}}
\newcommand{\RefBar}[1]{\makebox[\BarLen][l]{\rlap{\color{Track}\rule{\BarLen}{6.5pt}}\rlap{\color{Stone}\rule{#1\BarLen}{6.5pt}}\hspace*{.942\BarLen}\color{Rust}\rule[-1.6pt]{.9pt}{9.7pt}}}

\newcommand{\Hatch}[4]{\begin{scope}\clip (#1,#2) rectangle (#3,#4);\fill[Peach] (#1,#2) rectangle (#3,#4);\foreach \k in {-8,...,40}{\draw[Rust,line width=.55pt] ({#1+\k*1.5pt},#2)--++(5pt,7pt);}\end{scope}}
\newcommand{\CorrBar}{\tikz[baseline=0pt]{\fill[Track] (0,0) rectangle (\BarLen,6.5pt);\fill[Rust] (0,0) rectangle ({0.917*\BarLen},6.5pt);\Hatch{0.917*\BarLen+0.6pt}{0pt}{0.942*\BarLen}{6.5pt}}}
\newcommand{\HatchKey}{\tikz[baseline=-.5pt]{\Hatch{0pt}{0pt}{7pt}{7pt}}}
\ifbars
  \newcommand{\Hit}{\tikz[baseline=-3pt]\fill[Teal] (0,0) circle[radius=3.1pt];}
  \newcommand{\Miss}{\tikz[baseline=-3pt]\draw[Signal,line width=1pt] (0,0) circle[radius=2.7pt];}
\else
  \newcommand{\Hit}{\textcolor{Rust}{\rlap{$\checkmark$}\rlap{\kern.32pt$\checkmark$}\rlap{\raisebox{.25pt}{$\checkmark$}}\kern.32pt\raisebox{.25pt}{$\checkmark$}}}
  \newcommand{\Miss}{$\times$}
\fi
\newcommand{\Indent}{\hspace*{1em}}
\newcommand{\Group}[1]{\multicolumn{6}{@{}l}{\rule{0pt}{14pt}\sffamily\bfseries\footnotesize\color{Rust}#1}\\}
\DefineVerbatimEnvironment{SourceText}{Verbatim}{fontsize=\fontsize{7.8}{10.2}\selectfont,breaklines,breaksymbolleft={}}
\newtcolorbox{Panel}[2][]{enhanced,colback=Paper,colframe=Paper,boxrule=0pt,arc=3pt,left=9pt,right=9pt,top=5pt,bottom=5pt,before skip=7pt,after skip=9pt,
  fonttitle=\sffamily\small,coltitle=Ink,colbacktitle=Peach!75,toptitle=3.5pt,bottomtitle=3.5pt,titlerule=0pt,title={#2},#1}
\newcommand{\Name}[2]{{\ttfamily\color{Rust}#1}\hspace{.9em}#2}
\newcommand{\Strip}[1]{{\sffamily\footnotesize#1\par}\nointerlineskip\vspace{3pt}}
\newcommand{\Row}[3]{\foreach \i in {0,...,#2}{\LoopImg[width=#3\linewidth]{figures/#1-\i.jpg}\ifnum\i<#2\hfill\fi}}
\newcommand{\Waist}[4]{{\sffamily\footnotesize\textbf{#2}\hfill #3\quad\textbf{#4}\par}\nointerlineskip\vspace{3pt}\Row{waist-#1}{4}{.1965}\par\vspace{6pt}}
\newcommand{\Moment}[1]{{\sffamily\small\bfseries\textcolor{Rust}{#1}\par}\nointerlineskip\vspace{4pt}}
\newcommand{\Msg}[3]{\begin{minipage}[b]{.325\linewidth}\begin{minipage}[t][4.05cm][t]{\linewidth}\vspace{0pt}\LoopImg[width=\linewidth]{figures/trace-#1.jpg}\par\vspace{2.5pt}{\raggedright\sffamily\fontsize{7.6}{9.6}\selectfont\textcolor{Soft}{\ttfamily #2}\hspace{.5em}#3\par}\end{minipage}\end{minipage}}
\begin{document}
\ReportHeading
\vspace{4mm}

\begin{abstract}
Recent work shows that agents based on large language models can act as robot policies that plan movements and adapt them through visual feedback. These results use robots with parallel grippers, and it remains unclear whether the approach extends to dexterous manipulation, where an agent must coordinate multiple joints across the arms, hands and torso. We present \textbf{ProDigi}, an agentic policy for bimanual dexterous manipulation. In a one-time preparation phase, before it sees any task, ProDigi uses a robot model, camera calibration and basic motion-checking tools to write and test its own code for perception, motion planning and grasping. During a task, it plans each second of motion for all 57 joints of the \Pone{} robot from camera images and joint measurements, and then observes the result. To study such agents under controlled conditions, we introduce \textbf{\Dex}, which places a simulated \Pone{} in the 120 tasks of the \Robo{} benchmark. ProDigi solves 110 of these tasks (91.7\%), and 113 (94.2\%) with scoring corrections, compared with 89.2\% for the best published result on \Robo, which uses the original single-arm robot with a parallel-jaw gripper. Ablation studies show that preparation and a movable waist contribute most to this result, and that a newer model helps more than additional reasoning. On the physical robot, ProDigi succeeds zero-shot in 12 of 15 trials across five tasks, including sorting waste and stacking bowls.
\end{abstract}

\begin{figure}[!htb]
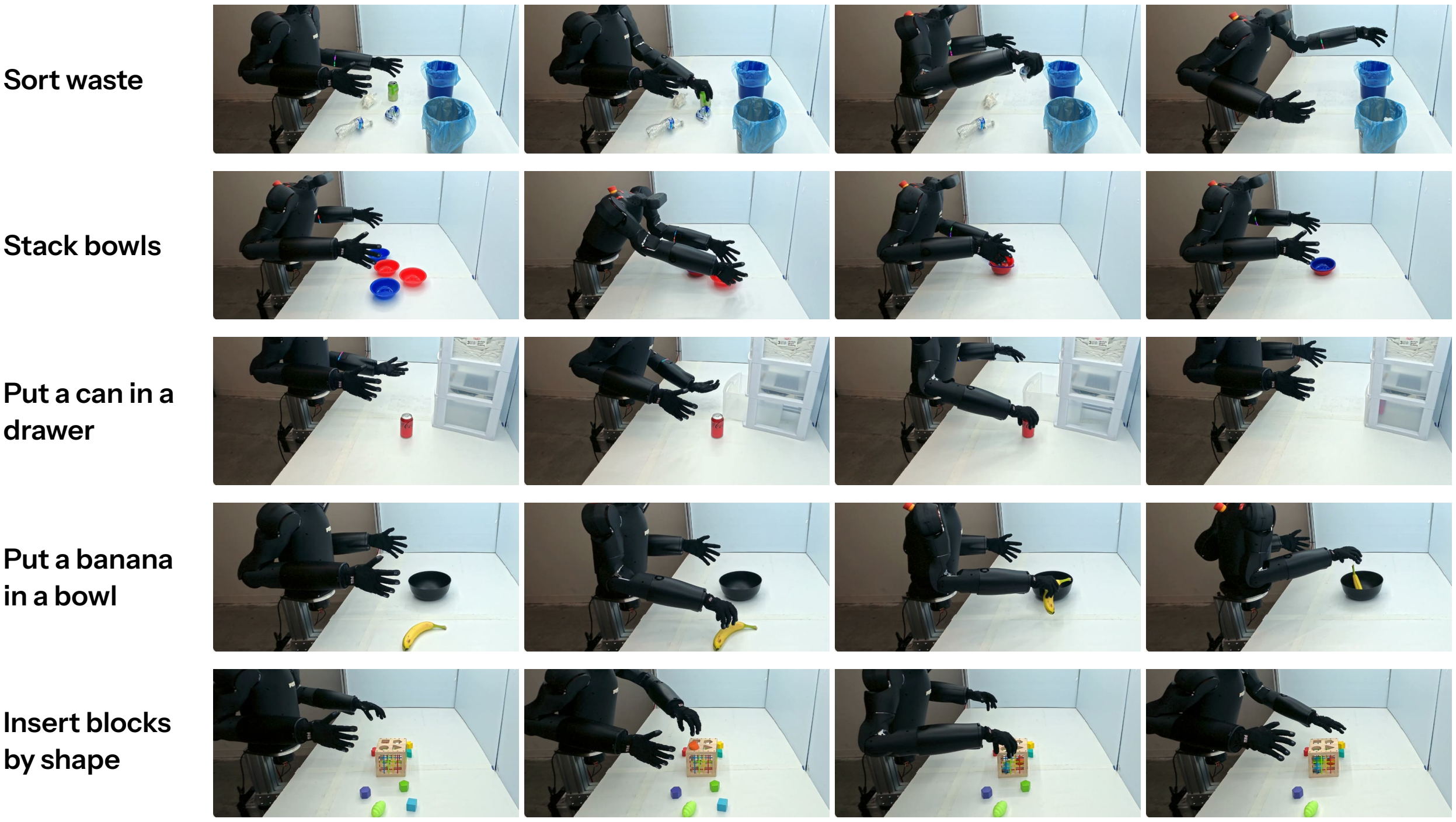

\newcommand{\TaskRow}[2]{\begin{minipage}[c]{.135\linewidth}\raggedright\sffamily\footnotesize\bfseries #2\end{minipage}\hfill\begin{minipage}[c]{.855\linewidth}\foreach \i in {0,...,3}{\LoopAdj[width=.2465\linewidth,trim={0 0 0 .14\height},clip]{figures/real-#1-\i.jpg}\ifnum\i<3\hfill\fi}\end{minipage}\par\vspace{4.8pt}}
\TaskRow{waste}{Sort waste}
\TaskRow{bowls}{Stack bowls}
\TaskRow{can}{Put a can in a drawer}
\TaskRow{banana}{Put a banana in a bowl}
\TaskRow{shapes}{Insert blocks by shape}
\caption{Real-robot tasks performed by ProDigi on \Pone. Each row shows one successful trial from start (left) to end (right).}\label{fig:teaser}
\end{figure}

\section{Introduction}\label{sec:intro}
Agents have changed how software is written, and they are now also used to control robots. Early work such as Code as Policies~\cite{codeaspolicies} and ProgPrompt~\cite{progprompt} showed that language models can translate natural-language instructions into executable robot programs. More recently, Astranomy~\cite{astranomy} and AMP1~\cite{amp1} showed that general-purpose AI models can act as robot policies that plan movements and adapt them through visual feedback. Both achieved strong results on \Robo~\cite{robolab} with robots that have parallel grippers. However, there are few systematic evaluations of such agents for dexterous manipulation. It is also unclear how to build an agent that generalizes across tasks, and how individual design choices affect its performance.

In this report, we study these questions with ProDigi, an agent for bimanual dexterous manipulation. We investigate whether the agentic approach extends to robots with dexterous hands, where the agent must coordinate individual fingers, both arms and the waist, and directly command all 57 joints of \Pone~\cite{proception1}. We also investigate whether an agent can develop its own control tools before it sees any task. In zero-shot trials on our \Pone{} robot, ProDigi sorted waste, stacked bowls in alternating colors and put a can in a drawer (Figure~\ref{fig:teaser}).

ProDigi works in two phases (Sec.~\ref{sec:method}). In the preparation phase (Sec.~\ref{sec:prep}), we give the agent a model of the robot, camera calibration data and basic tools for checking motion. Before it sees any task, the agent writes and tests its own Python code for perception, motion planning and grasping. In the execution phase (Sec.~\ref{sec:exec}), we give the agent a task in natural language. From camera images and joint measurements, it plans one second of motion for all 57 joints of the robot (22 per hand including the wrist, 5 per arm and 3 at the waist). It then observes the result and plans the next second.

To evaluate these capabilities and to study the design of an agentic harness, we must compare different versions of the agent on the same tasks. We therefore introduce \Dex, an extension of \Robo~\cite{robolab} to dexterous bimanual manipulation: we replace the single Franka Panda arm and two-finger gripper of \Robo{} with a simulated \Pone. We keep all 120 tasks and their original instructions.

ProDigi solved 91.7\% of the tasks on \Dex, compared with the state-of-the-art result of 89.2\% on \Robo~\cite{leaderboard}. Reviewing the failures, we found three tasks that RoboLab had scored incorrectly. Correcting these errors raised the success rate of ProDigi to 94.2\% (113 of 120). Sec.~\ref{sec:results} reports the results in simulation and on the physical robot.

Ablation studies on \Dex{} show how individual design choices affect performance. Without preparation, the success rate falls from 94.2\% to 75.8\%, even with our full set of tools. With preparation but without our control software, ProDigi still solves 90.8\% of the tasks. Waist mobility improves reach and task success: in one task, \Pone{} bends forward 44$^\circ$ to reach an onion, and with the waist locked it grabs the plate instead. Over all 120 tasks, locking the waist reduces success to 57.5\%. With only the two wrist cameras, ProDigi matches its success rate with all three cameras (94.2\%); with only the head camera, it solves 89.2\% of the tasks (Sec.~\ref{sec:ablation}).

These results are encouraging, but several limitations remain. One is speed. RoboLab pauses the simulation while the agent reasons, and in the baseline run these pauses total a median of 4~min 30~s per episode. On the real robot, an object can slip before the agent decides on its next action. Sec.~\ref{sec:respond} describes how the agent can respond during a movement.

Our contributions are as follows:
\begin{itemize}\setlength{\itemsep}{1pt}
\item ProDigi, an agent that prepares its own control code before it sees any task and then commands all 57 joints of a bimanual robot with dexterous hands.
\item \Dex, an extension of \Robo~\cite{robolab} to a bimanual robot with dexterous hands.
\item Controlled studies of preparation, supplied tools, observations, waist mobility, action horizon, controller access, model version and embodiment.
\item Zero-shot trials on five tasks with the physical \Pone.
\end{itemize}

\section{Method}\label{sec:method}
\begin{figure}[!t]
\input{figures/system.tex}
\caption{Overview of ProDigi. During preparation, Codex adds its own tools to the agent workspace before it sees a task. During execution, it uses that workspace to plan each movement. ProDigi checks the joint targets and sends them to the controller. After each movement, Codex receives the last four observations, each with three camera images and 57 joint angles.}\label{fig:system}
\end{figure}
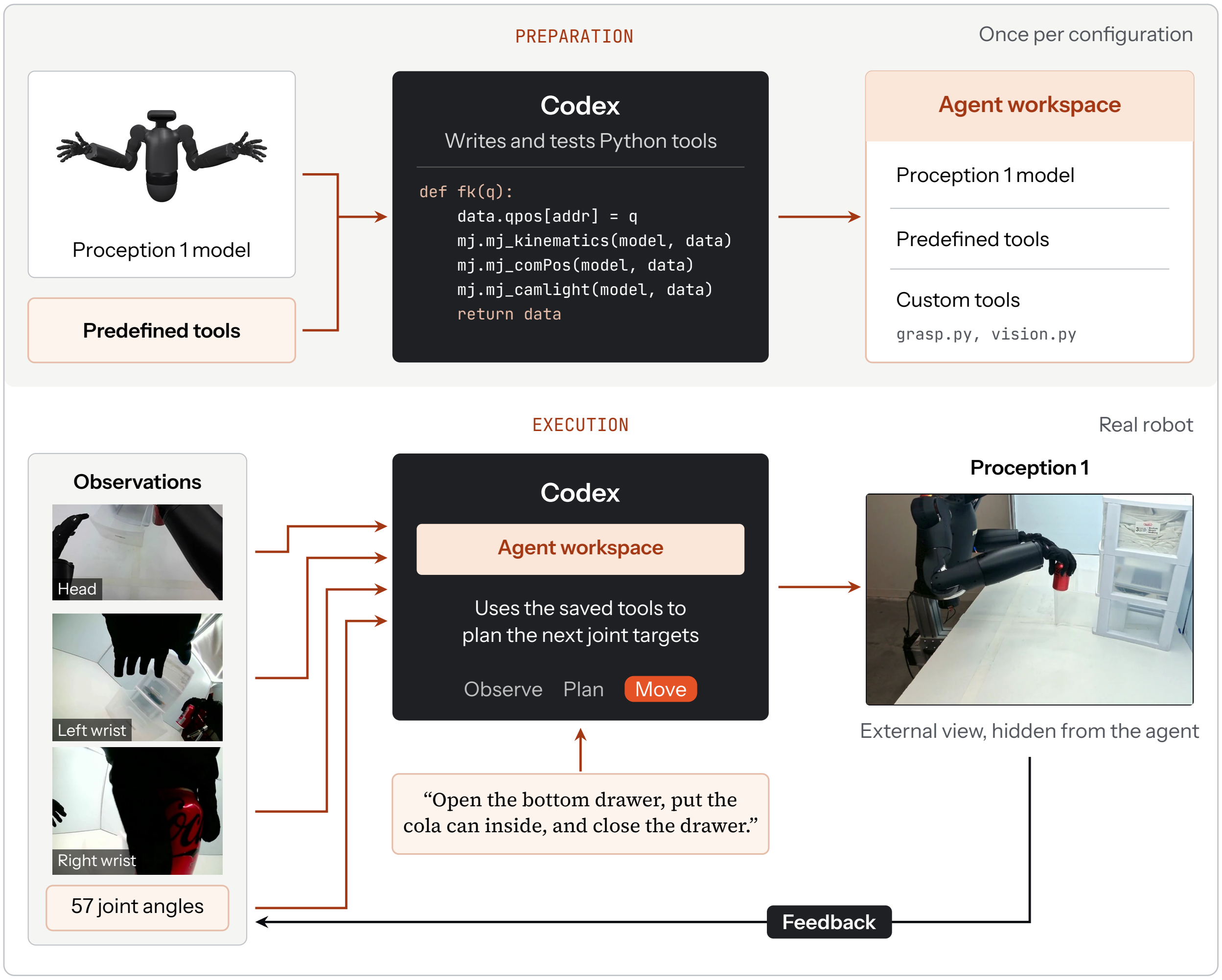
Before ProDigi receives its first task, it prepares to control a humanoid robot. From a robot model, camera calibration and a set of basic tools, it writes and tests its own Python code for perception, motion planning and grasping.

The agent then receives a task in natural language. From camera images and joint measurements, it decides how to move all 57 joints of \Pone, observes the result and adjusts its plan (Figure~\ref{fig:system}).

\subsection{Preparation}\label{sec:prep}
\Term{Inputs.}We give the agent the robot model, the starting pose, the joint limits, the camera calibration and tools for checking motion, and we ask it to write and test Python helpers for future tasks. The agent can run shell commands and access the public internet, but it does not yet receive a task instruction or live camera images. Appendix~\ref{app:inputs} gives an excerpt of the prompt, the supplied workspace and the seven robot tools.

\Term{Agent-written tools.}Before it sees the first task, the agent develops reusable Python tools for perception, motion planning and grasping. It uses the robot model to compute hand and camera positions, develops grasping strategies for objects of different sizes and writes tests to validate its code.

The baseline agent completed preparation in 8~min 40~s. We saved its workspace and conversation, and each of the 120 evaluation tasks starts from a fresh copy. The agent can thus reuse its tools, but it cannot learn from previous episodes. Appendix~\ref{app:files} shows seven of its files.

\subsection{Execution}\label{sec:exec}
At the start of each episode, the agent receives a fresh copy of the workspace and conversation saved during preparation, together with the task instruction and the initial observation. Appendix~\ref{app:episode} gives an excerpt of the episode instructions.

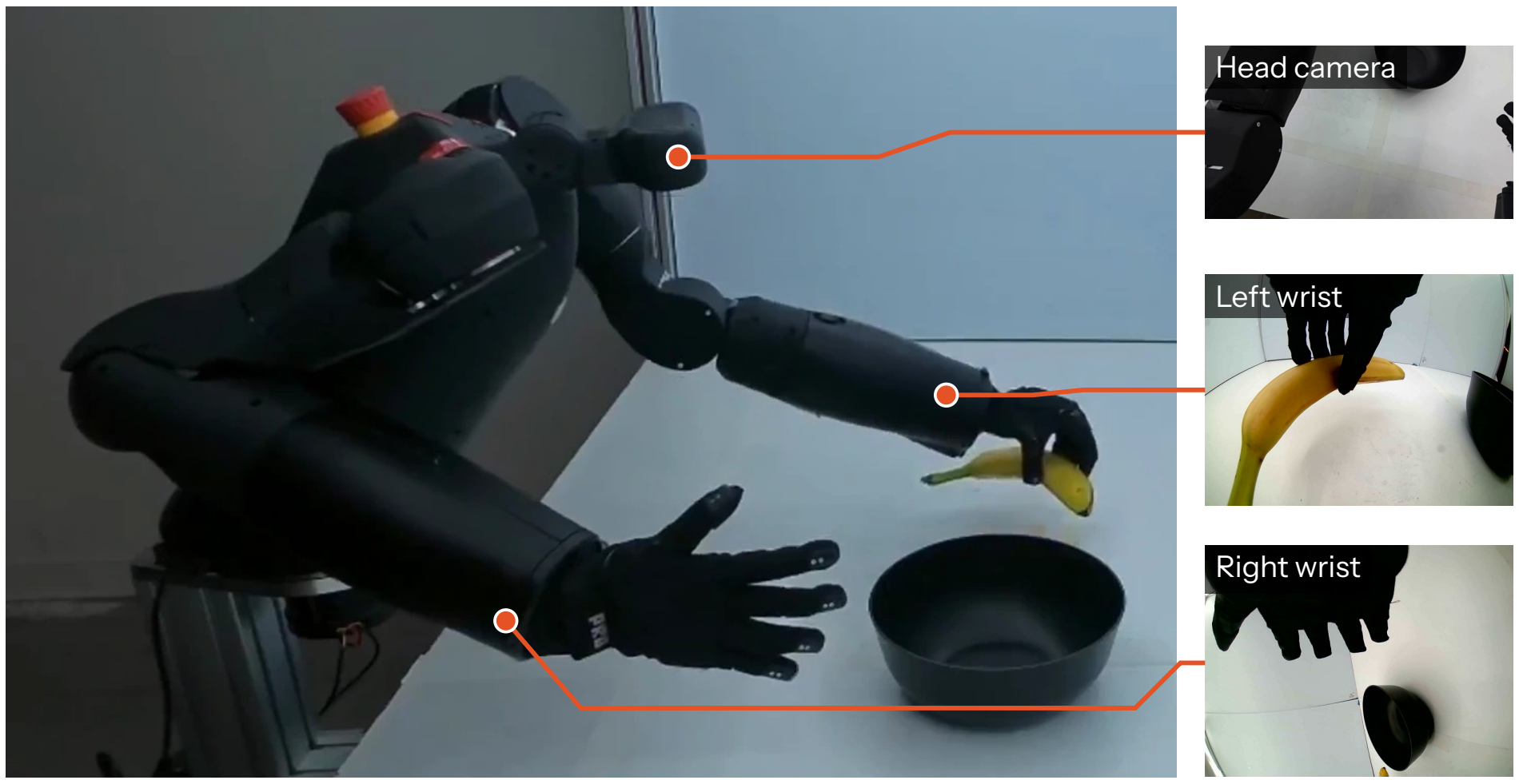
\begin{figure}[!htb]
\vspace{3mm}
\centering\begin{minipage}{.76\linewidth}\input{figures/rig.tex}\end{minipage}
\caption{Observation at one decision. The agent receives four samples spanning 0.8~s, each with one image from the head camera, one from each wrist camera and 57 measured joint angles. The external view is for illustration only.}\label{fig:observation}
\end{figure}

\Term{Observation space.}The head camera (640~$\times$~360) shows the workspace, and two wrist cameras (640~$\times$~480 each) show the area around each hand. Each observation pairs the three camera images with 57 measured joint angles. At each decision, the agent receives four samples spaced four control ticks apart at 15~Hz (Figure~\ref{fig:observation}).

Because the wrist cameras move with the hands, they give a close-up view of the grasp. In Figure~\ref{fig:observation}, the banana is outside the field of view of the head camera but clearly visible in the left wrist camera.

\begin{figure}[!htb]
\vspace{6mm}
\input{figures/action.tex}
\caption{The 57-dimensional action space of \Pone{} in the banana episode. Top: the measured pose at the end of each of the six decisions. Bottom: joint activity, the mean change in commanded angle for each group of joints. Each column is one of the 87 commands. A stronger teal shows a larger change.}\label{fig:action}
\end{figure}
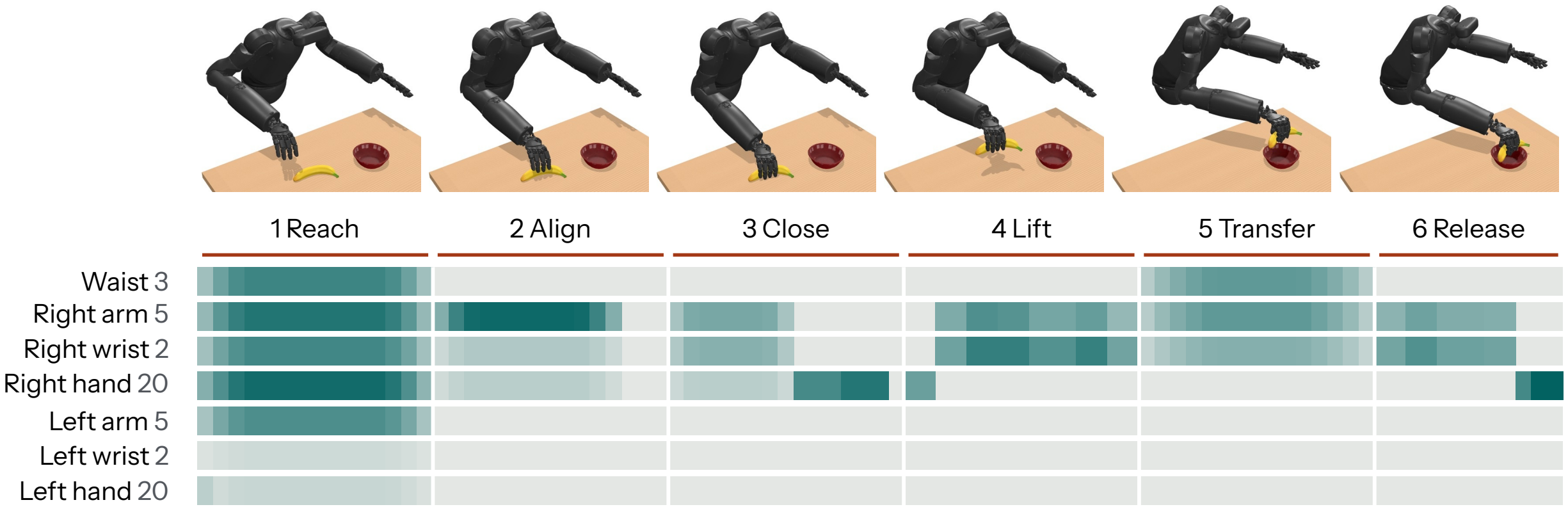

\Term{Action space.}The agent controls all 57 joints of \Pone: on each side, five arm joints, two wrist joints and 20 hand joints, and three joints at the waist. At each decision, the agent specifies one second of coordinated motion as a sequence of joint targets (Figure~\ref{fig:action}).

The robot executes the commands at 15~Hz before the agent receives the next observation. We call the number of commands in a sequence the \emph{action horizon}. If an object slips partway through a sequence, the remaining commands still run.

\subsection{Motion Verification}\label{sec:check}
The agent can check a planned movement before it starts. After stacking three bowls in a real trial, \Pone{} had to reach past the stack to pick up the last blue bowl (Figure~\ref{fig:grasp}). To avoid knocking over the stack, the agent estimated the position and size of the stack and modeled it as a box.

Before lowering the hands, the agent used the supplied clearance tool to check 33 poses along the planned movement. It predicted that the right palm would come closest to the box at the end of the reach, with a clearance of 18.6~mm.

\begin{figure}[!htb]
\Strip{\textbf{Real robot}}
\Row{bowl-real}{2}{.329}\par\vspace{6pt}
\Strip{\textbf{Planned movement}}
\Row{bowl-plan}{2}{.329}
\caption{Clearance check before a reach, at the start, middle and end of the movement. The blue box represents the stack of three bowls. The orange line shows the planned gap between the right palm and the box. Both views are aligned at the start and end of the reach.}\label{fig:grasp}
\end{figure}

At the end of the reach, the recorded joint angles placed the right palm 30.8~mm from the box. From a reconstruction of the rim of the top bowl in both wrist cameras, we estimate that the palm was about 5~cm from the rim.

\subsection{Closed-Loop Control}\label{sec:respond}
We also give the agent a tool, \Code{execute\_controller}, that runs the agent's own Python code while the robot moves. The code reads observations at 15~Hz and can adjust the next command or stop the movement so that the agent can replan.

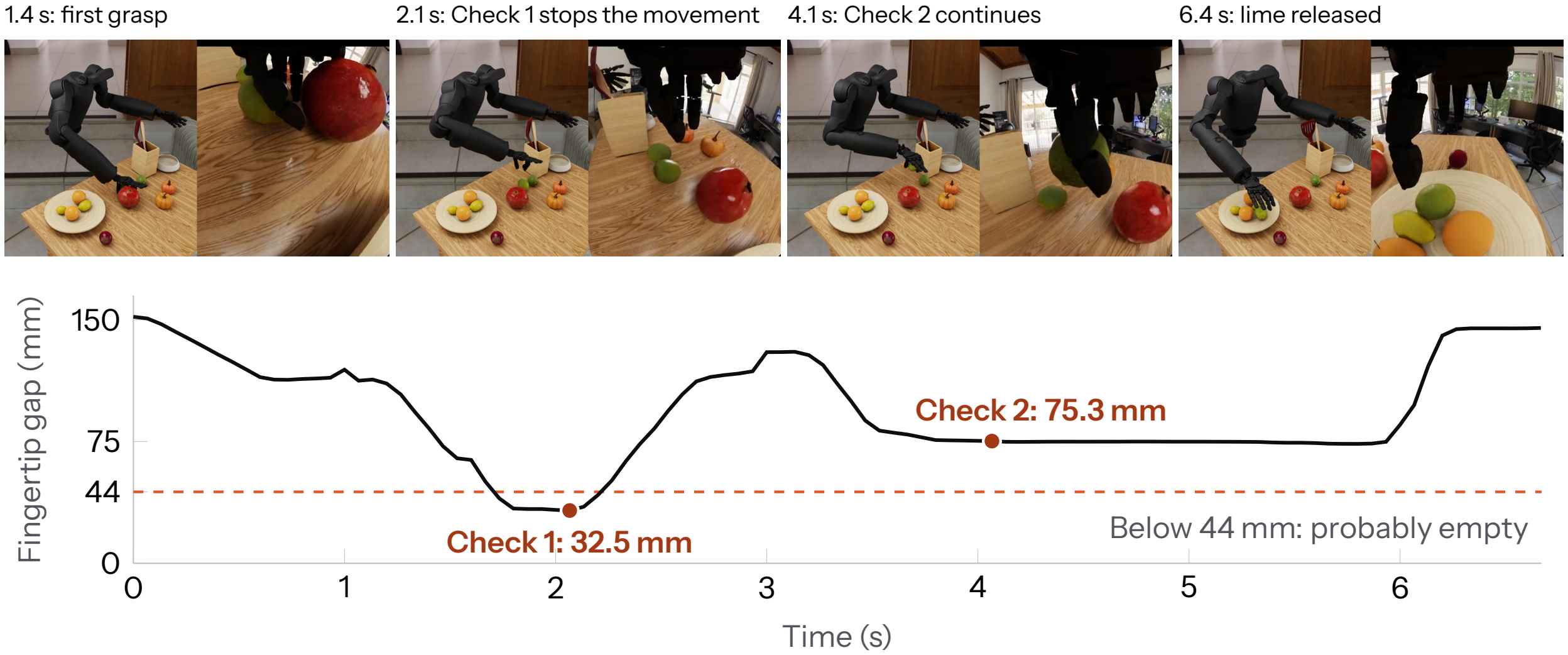
\begin{figure}[!t]
\input{figures/lime.tex}
\caption{Two attempts to pick up a lime. Top: the external view and the right wrist camera at four moments. Bottom: the fingertip gap over time. The code compares the gap with the 44~mm limit only at the two dots. The gap stays near 75~mm while the hand holds the lime and widens as the fingers release it over the plate.}\label{fig:lime}
\end{figure}

\Term{Example.}In one RoboLab episode, the agent picked up a lime. It wrote code that checks the grasp once, at the end of each lift, by measuring the gap between the thumb and the index and middle fingertips. A gap below 44~mm indicates that the hand is probably empty, and the movement then stops (Figure~\ref{fig:lime}).

In the first attempt, the check measured 32.5~mm, below the limit. The controller stopped the movement and reported ``grip may be empty.'' In the second attempt, the check measured 75.3~mm, above the limit. The agent adjusted its grasp and placed the lime on the plate.

\section{Experiments and Results}\label{sec:experiments}
\subsection{Experimental Setup}\label{sec:setup}
\Term{Robot.}We use \Pone~\cite{proception1}, a bimanual robot with two dexterous ProHands, an actuated waist, a head camera and two wrist cameras.

\Term{Benchmark.}\Dex{} uses all 120 tasks of \Robo~\cite{robolab} with their original instructions and with \Pone{} in place of the Franka Panda. Newton~\cite{newton} simulates the robot and its environment, and Isaac Sim~\cite{isaacsim} renders the camera images. We run one episode per task with seed~0 and report the overall success rate.

\Term{Baseline.}Unless stated otherwise, the agent uses GPT-6.3 Astra~\cite{astra63} with medium reasoning effort, all three cameras and a movable waist.

\Term{Scoring.}We corrected three baseline episodes that RoboLab had marked as failures. In two, utensils protruded above the rim of their containers. In the third, RoboLab registered both carton placements but did not mark the task as complete. We reviewed the same three tasks in all configurations.

\Term{Metrics.}In addition to task success, we report two measures of efficiency. \emph{Agent wait} is the total time per episode that the simulation pauses while the agent reasons. The number of \emph{movement decisions} indicates how often the agent submits a movement or calls a controller. We report the median of each over the 120 episodes.

\subsection{Main Results}\label{sec:results}
\Term{Simulation.}ProDigi solved 91.7\% of the tasks on \Dex{} as scored by the benchmark. With the three scoring corrections (Sec.~\ref{sec:setup}), its success rate is 94.2\% (113 of 120). Table~\ref{tab:results} compares these results with published results on \Robo~\cite{robolab}.

\Term{Real robot.}We recorded three trials of each of five tasks on the physical \Pone. ProDigi succeeded in 12 of the 15 trials, as shown in Table~\ref{tab:hardware}.

\begin{table}[!htb]
\begin{minipage}[t]{.555\linewidth}
  \captionof{table}{Success rates on \Robo~\cite{robolab} with the default instructions.}\label{tab:results}
  \small\renewcommand{\arraystretch}{1.2}\setlength{\BarLen}{1.6cm}
  \begin{tabular*}{\linewidth}{@{\extracolsep{\fill}}llr@{}}
  \toprule
  \Hd{Method} & & \Hd{Success rate}\\\midrule
  \textbf{ProDigi (ours)}$^{*}$ & \BarOn[Rust]{.917} & \textbf{91.7\%}\\
  \quad with corrected scoring$^{\dagger}$ & \CorrBar & \textbf{94.2\%}\\\midrule
  silos-0~\cite{leaderboard} & \BarOn{.892} & 89.2\%\\
  AMP1~\cite{amp1} & \BarOn{.860} & 86.0\%\\
  Astranomy Agentic~\cite{astranomy} & \BarOn{.748} & 74.8\%\\
  CamUVA-Cosmos3-Nano~\cite{leaderboard} & \BarOn{.668} & 66.8\%\\
  TG-WGI-RSI~\cite{tgwgirsi} & \BarOn{.610} & 61.0\%\\
  Cosmos3-Nano + ARC~\cite{arc} & \BarOn{.488} & 48.8\%\\\bottomrule
  \end{tabular*}
\end{minipage}\hfill
\begin{minipage}[t]{.415\linewidth}
  \captionof{table}{Real-robot trials on \Pone. \protect\Hit~success, \protect\Miss~failure.}\label{tab:hardware}
  \small\renewcommand{\arraystretch}{1.2}\setlength{\tabcolsep}{2.4pt}
  \begin{tabular*}{\linewidth}{@{\extracolsep{\fill}}lcccr@{}}
  \toprule
  & \multicolumn{3}{c}{\Hd{Trial}} & \\\cmidrule(lr){2-4}
  \Hd{Task} & \Hd{1} & \Hd{2} & \Hd{3} & \Hd{Success}\\\midrule
  Sort waste & \Hit & \Hit & \Miss & 2/3\\
  Stack bowls & \Hit & \Hit & \Hit & 3/3\\
  Can in a drawer & \Hit & \Hit & \Miss & 2/3\\
  Banana in a bowl & \Hit & \Hit & \Hit & 3/3\\
  Insert blocks by shape & \Hit & \Hit & \Miss & 2/3\\\midrule
  \textbf{Total} & & & & \textbf{12/15}\\\bottomrule
  \end{tabular*}
\end{minipage}
  \Note{$^{*}$\,ProDigi ran on a simulated \Pone, a bimanual robot with dexterous hands. The other methods use the standard RoboLab setup, a single Franka Panda arm with a two-finger gripper~\cite{robolab}, and their trial counts vary. Their results come from the leaderboard~\cite{leaderboard} and from Table~1 of ARC~\cite{arc}.\\
  $^{\dagger}$\,\HatchKey\,Includes three more successes that we confirmed when we reviewed the same run (Sec.~\ref{sec:setup}).}
\end{table}

\section{Ablation Studies}\label{sec:ablation}
The baseline uses full preparation, four samples from all three cameras, a movable waist, 15 steps per decision and Astra 6.3 at medium effort. We change one component of the baseline at a time and run the same 120 tasks (Table~\ref{tab:ablation}).

\begin{table}[!htb]
  \caption{Ablation studies on the 120 tasks of \Dex.}\label{tab:ablation}
  \small\renewcommand{\arraystretch}{1.1}\setlength{\BarLen}{3.1cm}
  \begin{tabular*}{\linewidth}{@{\extracolsep{\fill}}lBrrrr@{}}
  \toprule
  \Hd{Setup} & & \Hd{Solved} & \Hd{Success} & \Hd{Agent wait} & \Hd{Decisions}\\\midrule
  \textbf{Baseline} & \RateBar[Rust]{.942} & \textbf{113/120} & \textbf{94.2\%} & 4m 30s & 12.5\\
  \Group{Preparation and supplied tools}
  \Indent Reduced tools & \RefBar{.908} & 109/120 & 90.8\% & 5m 01s & 14.5\\
  \Indent No preparation, full toolset & \RefBar{.758} & 91/120 & 75.8\% & 4m 37s & 11\\
  \Group{Observation history}
  \Indent Latest sample only & \RefBar{.892} & 107/120 & 89.2\% & -- & --\\
  \Group{Camera views}
  \Indent Head only & \RefBar{.892} & 107/120 & 89.2\% & -- & --\\
  \Indent Both wrists only & \RefBar{.942} & 113/120 & 94.2\% & -- & --\\
  \Group{Waist mobility}
  \Indent Fixed waist & \RefBar{.575} & 69/120 & 57.5\% & 10m 39s & 28\\
  \Group{Action horizon}
  \Indent 32 steps, 2.13 s of motion & \RefBar{.933} & 112/120 & 93.3\% & 3m 45s & 9\\
  \Group{Controller access}
  \Indent Fixed + controller & \RefBar{.950} & 114/120 & 95.0\% & 5m 04s & 11\\
  \Indent Flexible + controller & \RefBar{.925} & 111/120 & 92.5\% & 5m 24s & 12\\\bottomrule
  \end{tabular*}
  \Note{The red mark on each bar shows the success rate of the baseline. Agent wait and decisions are medians per episode. Each action sequence or controller call counts as one movement decision, even if the controller adjusts the motion several times. A dash means that we do not report the value.}
\end{table}

\Term{Preparation and supplied tools.}We remove two components independently. Without preparation, the agent receives its first task immediately. With reduced tools, the agent still prepares, but it must develop its own control software from the robot model, the camera calibration, the initial pose and the joint limits.

Preparation had a much larger effect on performance than the supplied tools. Without our control software, the agent still solved 90.8\% of the tasks by developing its own tools during preparation. Without preparation, success fell by 18.3 percentage points, although the agent kept the full toolset.

\Term{Observation history.}With only the latest images and joint angles, success fell by five percentage points. With several samples, the agent can compare how the hand and the object moved and thus tell whether the object slipped.

\Term{Camera views.}With only the two wrist cameras, ProDigi matched its success rate with all three cameras (94.2\%). With only the head camera, it solved 89.2\% of the tasks. The wrist cameras give a close-up view of the grasp (Sec.~\ref{sec:exec}).

\Term{Waist mobility.}The waist changes both the reach of the arms and the view of the head camera. With all three waist targets fixed at zero, success fell by 36.7 percentage points, and the median agent wait and the median number of movement decisions per episode both more than doubled.

\begin{figure}[!htb]
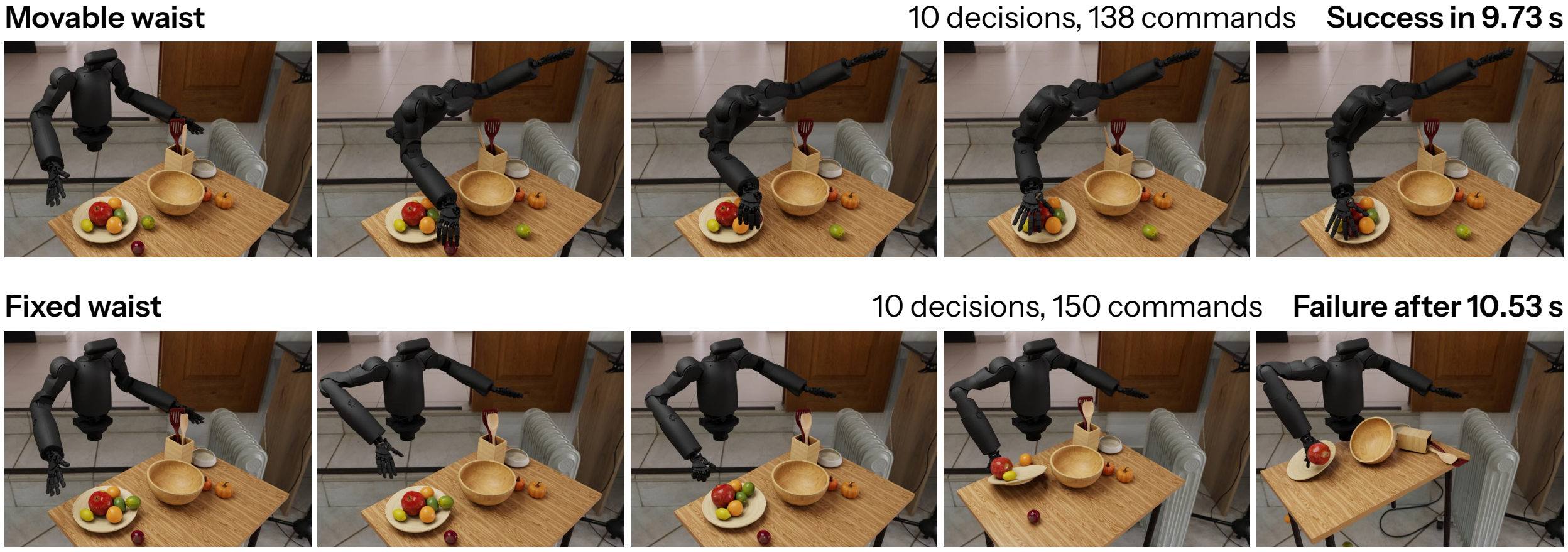

\Waist{onion-move}{Movable waist}{10 decisions, 138 commands}{Success in 9.73~s}
\Waist{onion-fixed}{Fixed waist}{10 decisions, 150 commands}{Failure after 10.53~s}
\caption{Put the onion on the plate, with a movable and a fixed waist. Each row shows five evenly spaced moments from start to end.}\label{fig:waist}
\end{figure}

In one task, \Pone{} bent forward 44$^\circ$ at the waist to reach an onion. With the waist fixed, it grabbed the plate instead and scattered the fruit (Figure~\ref{fig:waist}). Appendix~\ref{app:waist} shows two more tasks.

\Term{Action horizon.}The baseline submits 15 steps, or 1.00~s of motion, per decision. We compared it with 32 steps, or 2.13~s. With the longer horizon, the agent made fewer decisions per episode and solved one fewer task, and the median agent wait fell by 45~s.

\Term{Controller access.}Task success stayed about the same with access to a controller. We compared three setups on the same 120 tasks. The baseline and \emph{Fixed + controller} differ only in the controller tool, and both submit 15 commands at a time. \emph{Flexible + controller} also lets the agent submit 1 to 30 commands and choose its observation samples. The lime example in Sec.~\ref{sec:respond} comes from this run.

\subsection{Model Capability}\label{sec:capability}
A newer model improved performance more than additional reasoning did. On the same 120 tasks, Astra 6.3 solved 27 more tasks than Astra 6.2, and raising the reasoning effort from low to high added 17 (Table~\ref{tab:capability}).

\begin{table}[!htb]
  \caption{Effect of the model version and the reasoning effort. Agent wait and decisions are medians per episode.}\label{tab:capability}
  \small\renewcommand{\arraystretch}{1.22}\setlength{\BarLen}{3.3cm}
  \begin{tabular*}{\linewidth}{@{\extracolsep{\fill}}lBrrrr@{}}
  \toprule
  \Hd{Setup} & & \Hd{Tasks solved} & \Hd{Success rate} & \Hd{Agent wait} & \Hd{Decisions}\\\midrule
  \multicolumn{6}{@{}l}{\Hd{Model version} \Sub{All at medium effort}}\\
  Astra 6 & \RateBar{.517} & 62/120 & 51.7\% & 15m 44s & 36\\
  Astra 6.2 & \RateBar{.717} & 86/120 & 71.7\% & 7m 18s & 22.5\\
  \textbf{Astra 6.3 (baseline)} & \RateBar[Rust]{.942} & \textbf{113/120} & \textbf{94.2\%} & 4m 30s & 12.5\\\midrule
  \multicolumn{6}{@{}l}{\Hd{Reasoning effort} \Sub{All with Astra 6.3}}\\
  Low & \RateBar{.808} & 97/120 & 80.8\% & 3m 41s & 12.5\\
  \textbf{Medium (baseline)} & \RateBar[Rust]{.942} & \textbf{113/120} & \textbf{94.2\%} & 4m 30s & 12.5\\
  High & \RateBar{.950} & 114/120 & 95.0\% & 5m 45s & 14.5\\\bottomrule
  \end{tabular*}
\end{table}

Astra 6.3 solved nearly twice as many tasks as Astra 6, with less than a third of the agent wait and about a third as many decisions. Medium effort gave almost all of the benefit of more reasoning, and each step up in effort increased the agent wait.

Each setup performed its own preparation, so the results reflect both the code that the model wrote and its decisions during execution.

\subsection{Embodiment}\label{sec:embodiment}
The same agent can control a different robot, but the body of the robot matters. We ran ProDigi on the same 120 tasks with the Franka Panda of RoboLab~\cite{robolab}, for which GPT-6.3 Astra wrote new control code during preparation. ProDigi solved 46 more tasks with \Pone{} (Table~\ref{tab:embodiment}).

\begin{table}[!htb]
  \caption{Tasks solved by each robot.}\label{tab:embodiment}
  \small\renewcommand{\arraystretch}{1.22}\setlength{\BarLen}{5.4cm}
  \begin{tabular*}{\linewidth}{@{\extracolsep{\fill}}lBrr@{}}
  \toprule
  \Hd{Robot} & & \Hd{Tasks solved} & \Hd{Success rate}\\\midrule
  Franka Panda & \RateBar{.558} & 67/120 & 55.8\%\\[-1pt]
  \multicolumn{4}{@{}l}{\Sub{One arm, two-finger gripper, fixed base}}\\
  \textbf{\Pone} & \RateBar[Rust]{.942} & \textbf{113/120} & \textbf{94.2\%}\\[-1pt]
  \multicolumn{4}{@{}l}{\Sub{Two arms, two ProHands, movable waist}}\\\bottomrule
  \end{tabular*}
\end{table}

\begin{figure}[!htb]
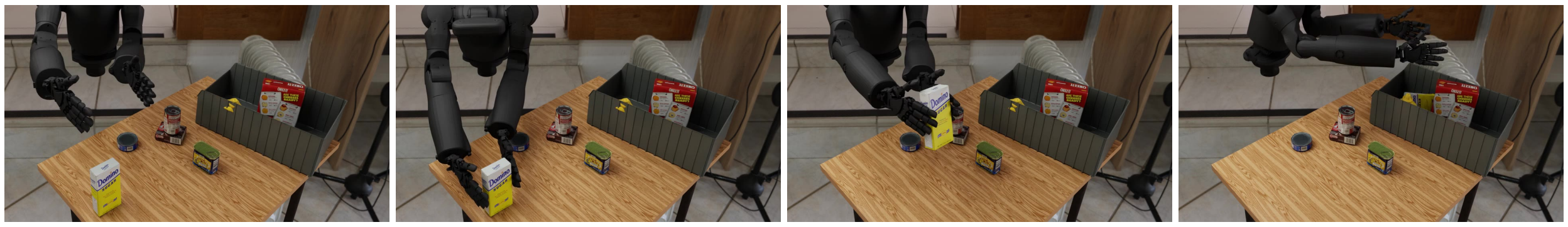

{\sffamily\footnotesize\textbf{Franka Panda}\quad Tips the box over, then struggles to lift it, even on its edge.\par}\nointerlineskip\vspace{3pt}
\Row{sugar-franka}{3}{.2465}\par\vspace{6pt}
{\sffamily\footnotesize\textbf{\Pone}\quad Holds the box from both sides and lifts it into the bin.\par}\nointerlineskip\vspace{3pt}
\Row{sugar-proception}{3}{.2465}
\caption{Both robots try to pick up the same sugar box. Time runs from left to right. The Franka frames marked 6$\times$ come from the sped-up part of the replay.}\label{fig:sugar}
\end{figure}

\Pone{} was not better at everything. The Franka Panda solved three tasks that \Pone{} missed, including putting a whiteboard marker in a mug. Because the two robots differ in arms, hands and reach, the scores do not show which difference matters most. Figure~\ref{fig:sugar} shows how each robot handles the same box.

\section{Qualitative Findings of Agent Behavior}\label{sec:qualitative}
The messages that the agent writes during a trial show when it tries again and when it moves on. In one real shape-sorting trial, the agent changed its grip after the orange cylinder slipped away. Later in the same trial, it left a blue cube wedged in its slot and reached for another block. Figure~\ref{fig:traces} shows its messages, and Appendix~\ref{app:traces} gives two more examples.

\begin{figure}[!htb]
\Moment{A missed grasp}
\Msg{retry-0}{01:41}{The cylinder slid left during the first grasp and stayed upright. I'll use its new position to line up the thumb between two fingertips and close more gradually.}\hfill
\Msg{retry-1}{03:06}{The cylinder is lifted and over the round opening. I'll make a small alignment adjustment using both wrist views before releasing it.}\hfill
\Msg{retry-2}{03:55}{The orange cylinder went through the round slot and is visible inside the box. I'll line up the right hand with the light-blue cube next.}\par\vspace{5pt}
\Moment{A stuck cube}
\Msg{cube-0}{10:42}{I lifted and straightened the cube. It's upright on the edge of the square slot now, so I'll guide it sideways toward the center.}\hfill
\Msg{cube-1}{12:33}{The cube is still lodged in the square opening. Further nudging shifted the box, so I'll leave the cube in place for now and work on the green pentagon.}\hfill
\Msg{cube-2}{14:07}{The left hand has lifted the green pentagon. I'll keep it above the cube while I line it up with the pentagonal opening.}\par
\caption{Agent messages during a real shape-sorting trial. Each picture shows the head camera (large), the left wrist camera (top right) and the right wrist camera (bottom right).}\label{fig:traces}
\end{figure}

\vspace*{-8pt}
\section{Limitations and Future Work}\label{sec:limitations}
ProDigi has three main limitations: speed, reliability and simulation physics.

\Term{Speed.}ProDigi spends much more time reasoning than moving. RoboLab pauses the simulation during inference, but the physical robot must wait between movements. This limits the ability of the agent to respond to fast changes in the environment.

\Term{Reliability.}Manipulation remains sensitive to small errors in perception and control. Objects can slip, grasps can fail, and the agent cannot always recover. Direct tactile feedback could help the agent detect these failures earlier.

\Term{Simulation physics.}In some grasps, the simulated fingers pass into an object and stick to it as the hand opens. We suspect that the contact settings that we used in Newton cause this behavior and that it accounts for most of the failures of the baseline.

\section{Conclusion}\label{sec:conclusion}
We presented ProDigi, an agentic policy for bimanual dexterous manipulation. ProDigi writes and tests its own control code before it sees any task, and then plans the motion of all 57 joints of \Pone{} from camera images and joint measurements. To evaluate such agents, we extended \Robo{} to dexterous manipulation with \Dex, which places a simulated \Pone{} in its 120 tasks. ProDigi solved 113 of these tasks and succeeded zero-shot in 12 of 15 trials on the physical robot. Through controlled studies on \Dex, we show how different aspects of the agent's design affect performance.

We will release \href{https://github.com/Proception-AI/pro-digi}{ProDigi and \Dex} so that researchers can reproduce our experiments, evaluate their own agents and build on our work. We hope that the community will share results and contribute new tasks that show where current agents still struggle.

\needspace{22\baselineskip}

\clearpage
\appendix
\section{Preparation Inputs}\label{app:inputs}
\begin{Panel}{\textbf{Preparation prompt} (excerpt)}
\begin{SourceText}
You will control a robot. During preparation, you can build and test helpers for
future tasks. Each episode starts with a copy of this conversation and workspace.
When an episode begins, you receive the task and the first observation. You choose
the robot's actions and receive a new observation after each submission.

Read /workspace/AGENTS.md for the workspace guide and preparation deadline.

The head camera looks down 50 degrees when the waist is level. Both neck joints stay fixed. The waist moves the head and both arms. Each wrist camera sits on its forearm, upstream of the two wrist joints. Use the measured angles from the same frame for every view.
\end{SourceText}
\end{Panel}

\begin{Panel}{\textbf{Supplied workspace} (selected files)}
\begin{SourceText}
AGENTS.md                  Workspace guide and deadlines
PREPARATION.md             Preparation instructions
toolbox/
  control/
    README.md              Tool instructions
    robot.json             Robot model
    initial.npy            Initial joint configuration
    overview.json          Head camera calibration
    wrist.json             Wrist camera calibration
    triangulate_point.py   Estimate a point in 3D
    scene_clearance.py     Check estimated obstacles
  policy_reference/
    README.md              Observation and action guide
    contract.json          Input shapes, joint order and limits
\end{SourceText}
\end{Panel}

\subsubsection{Robot tools supplied by the harness}
{\small\renewcommand{\arraystretch}{1.2}
\begin{tabularx}{\linewidth}{@{}p{5.3cm}X@{}}
\toprule
\Code{triangulate\_point} & Estimate the 3D position of a point from matching pixels in calibrated camera views.\\
\Code{check\_wrist\_reachability} & Check whether the wrist can reach the requested angles.\\
\Code{check\_kinematic\_feasibility} & Check joint positions, changes between commands and wrist reachability along a trajectory.\\
\Code{check\_scene\_clearance} & Estimate the distance between the moving robot and boxes that the agent supplies.\\
\Code{joint\_feedback} & Compare measured joint angles with the previous commands.\\
\Code{submit\_actions} & Send a trajectory to the controller and wait for the next observation or the end of the episode.\\
\Code{finish\_episode} & Request an early stop. RoboLab determines whether the task succeeded.\\
\bottomrule
\end{tabularx}}

\section{Files Written by the Agent During Preparation}\label{app:files}
\begin{Panel}{\Name{bot.py}{Before it submits a motion, the agent can check all 57 targets at each step for joint limits, speed limits and feasible waist motion.}}
\begin{SourceText}
def validate(start, rows):
    prev = np.array(start, float)
    for i, r in enumerate(rows):
        r = np.asarray(r, float)
        if r.shape != (57,) or not np.isfinite(r).all():
            raise ValueError("invalid row")
        if (r < lo).any() or (r > hi).any():
            raise ValueError(f"row {i} position")
        a = np.abs(r - prev) / step
        if max(a) > 1.0000006:
            raise ValueError(f"row {i} {names[a.argmax()]} too fast {max(a):.3f}x")
        probot.check_waist(r[-3:], prev[-3:], 15)
        prev = r
\end{SourceText}
\end{Panel}

\begin{Panel}{\Name{grasp.py}{Given a gap in millimeters, this function estimates the joint angles for a pinch.}}
\begin{SourceText}
def pinch(gap_mm):
    """Interpolated thumb vs fingers, width in mm along F. Rough pinch center [82,75,14] mm."""
    a, b, c, m, p, j, k, l, r = [
        np.interp(gap_mm, profile[:, 0], col) for col in profile.T[1:]
    ]
    return hand([m, j, m, l], [p, k, p, r], (a, b, c, 20), abd=(-10, 0, 9, 19))
\end{SourceText}
\end{Panel}

\begin{Panel}{\Name{vision.py}{For a pixel in one camera, the agent estimates where the same point would appear in another view at several possible heights.}}
\begin{SourceText}
def trace(src, uv, dst, zs=np.arange(-0.15, 0.251, 0.025), axis=2):
    """For a selected pixel, list corresponding pixels in a second view by height."""
    p = src.plane(uv, np.asarray(zs), axis)
    pix = dst.project(p)
    print("xyz (m) -> pixel")
    for a, b in zip(p, pix):
        if np.all(b >= 0) and np.all(b < dst.size):
            print(a.round(4), b.round(1))
    return p, pix
\end{SourceText}
\end{Panel}

\begin{Panel}{\Name{modelinfo.py}{The agent uses MuJoCo~\cite{mujoco} to compute body and camera poses from joint angles.}}
\begin{SourceText}
def fk(q):
    data.qpos[addr] = q
    mj.mj_kinematics(model, data)
    mj.mj_comPos(model, data)
    mj.mj_camlight(model, data)
    return data
\end{SourceText}
\end{Panel}

\begin{Panel}{\Name{profile\_fit.py}{The agent fits a hand pose to a requested gap using points on the fingertip collision surfaces.}}
\begin{SourceText}
        o, A = pose(q, "R")
        errors = []
        for i in [0, 1, 2, 4]:
            v = (_cloud2(67 + 4 * i) - o) @ A * 1000
            f, n, t = v.T
            s = 1 if i == 0 else -1
            w = np.exp(s * (f - 82) / 2)
            y = np.average(v, axis=0, weights=w)
            contact = max(f) if i == 0 else min(f)
            errors.extend(
                [
                    contact - (82 - s * width / 2),
                    0.18 * (y[1] - (75 if i != 4 else 65)),
                    0.22 * (max(n) - (92 if i != 4 else 80)),
                ]
            )
\end{SourceText}
\end{Panel}

\begin{Panel}{\Name{test\_helpers.py}{This test checks whether each hand can reach a top-down grasp within one millimeter of the target in the model.}}
\begin{SourceText}
def test_plan():
    q = home.copy()
    for s in "LR":
        p = np.array([sign[s] * 0.15, 0.45, 0.08])
        q = topgrasp(q, s, p, 65, verbose=False)
        assert_allclose(point(q, s, [0.082, 0.075, 0.014]), p, atol=0.001)
        assert_allclose(pose(q, s)[1][:, 1], [0, 0, -1], atol=0.005)
\end{SourceText}
\end{Panel}

\begin{Panel}{\Name{QUICK.md}{The agent left itself a guide to the coordinate system and camera views.}}
\begin{SourceText}
## Locate points

Station_base metres, +X robot right, +Y forward away from torso, +Z up. Table height is scene dependent. H is head, L and R are forearm cameras. Each Obs reads rotation_deg and matching joint row, including waist. Only use static landmarks between instants. `Obs(i,slot=-1)` loads observation i, latest history slot by default. Padded slots rejected.
\end{SourceText}
\end{Panel}

\needspace{20\baselineskip}
\section{Episode Instructions}\label{app:episode}
\begin{Panel}{\textbf{Episode instructions} (excerpt)}
\begin{SourceText}
Live robot control has begun.

Objective: Pick up the banana and place it in the bowl
You have 50 simulated seconds from reset. Send 15 rows at 15 Hz. Each row sets 57 joint targets for both arms, wrists, hands and the shared waist.
Each chunk ends with an observation. The robot may still be moving.
Each observation reports the time left. The simulation pauses while you think.

How far the wrist can tilt sideways depends on how far it is bent.

RoboLab ends the episode when it detects success. Use finish_episode only if you cannot safely continue.

For pickup-only tasks, keep lifting the object until RoboLab registers success, as long as your grip stays secure and you can safely lift higher.

IMPORTANT: Avoid unnecessarily bumping into objects and the table.
\end{SourceText}
\end{Panel}

\needspace{26\baselineskip}
\section{Additional Agent Messages}\label{app:traces}
\begingroup\raggedright
\Moment{Conflicting views}
\Msg{can-0}{00:05}{I see a blue recycling bin and a gray trash bin. I'll locate the four items from the camera views and check each grasp and drop as I go.}\hfill
\Msg{can-1}{01:14}{The wrist views put the can several centimeters closer than the head view suggested. I'm using the closer views to line up the fingers before lowering the hand.}\hfill
\Msg{can-2}{02:58}{The green can is visible inside the blue recycling bin. I'll withdraw the left hand above the rim and line up the right hand for the clear bottle.}\par\vspace{5pt}
\Moment{A shifted box}
\Msg{turn-0}{07:57}{The cylinder is over the round opening. Small arm movements have shifted it across the rim, so I'm using both wrist views to fine-tune the release.}\hfill
\Msg{turn-1}{08:47}{The orange cylinder went through the round opening. Both blocks are visible inside. The box rotated slightly during placement, so I'll measure the pentagonal opening again for the green block.}\hfill\hspace*{.325\linewidth}\par\vspace{7pt}
\captionof{figure}{Agent messages in two more situations: a waste-sorting trial (top) and a shape-sorting trial (bottom). Each picture shows the head camera (large), the left wrist camera (top right) and the right wrist camera (bottom right).}\label{fig:tracesmore}
\par\endgroup

\needspace{36\baselineskip}
\section{Fixed and Movable Waist}\label{app:waist}
\begingroup\raggedright
\newcommand{\Case}[2]{{\sffamily\small\textcolor{Rust}{\textbf{(#1)}}~\textbf{#2}\par}\vspace{2pt}}
\Case{a}{Put the banana in the bowl}
\Waist{banana-move}{Movable waist}{6 decisions, 87 commands}{Success in 6.33~s}
\Waist{banana-fixed}{Fixed waist}{50 decisions, 740 commands}{Success in 49.87~s}
\vspace{4pt}
\Case{b}{Put the mustard in the right bin}
\Waist{mustard-move}{Movable waist}{9 decisions, 125 commands}{Success in 8.87~s}
\Waist{mustard-fixed}{Fixed waist}{26 decisions, 390 commands}{Success in 26.53~s}
\captionof{figure}{Two more tasks with a movable and a fixed waist. \textbf{(b)}~The fixed-waist run ends in an unlikely success. After losing its grip several times and tipping the bottle onto its side, \Pone{} stands it upright, grasps it again and lifts it into the bin.}\label{fig:waistmore}
\par\endgroup
\end{document}

%% file: figures/system.tex
\begin{tikzpicture}[x=\linewidth/100,y=\linewidth/100,
 every node/.style={inner sep=0pt,outer sep=0pt,font=\sffamily\fontsize{7.8}{9.6}\selectfont},
 dark/.style={fill=Ink!92,rounded corners=3pt},card/.style={draw=PeachEdge,fill=Peach!45,rounded corners=2.5pt,line width=.6pt},
 go/.style={-{Stealth[length=5pt,width=4.6pt]},Rust,line width=.9pt},cam/.style={fill=black,fill opacity=.6,text opacity=1,text=white,font=\sffamily\fontsize{6.2}{7}\selectfont,inner sep=2pt}]
% Preparation
\fill[Paper,rounded corners=4pt] (0,0) rectangle (100,-31.5);
\node[text=Rust,font=\ttfamily\fontsize{7.6}{9}\selectfont] at (47,-2.6) {PREPARATION};
\node[anchor=east,text=Soft] at (98,-2.6) {Once per configuration};
\filldraw[draw=Hair,fill=white,rounded corners=2.5pt] (2,-5.5) rectangle (24,-22.5);
\node at (13,-12.4) {\includegraphics[width=.19\linewidth]{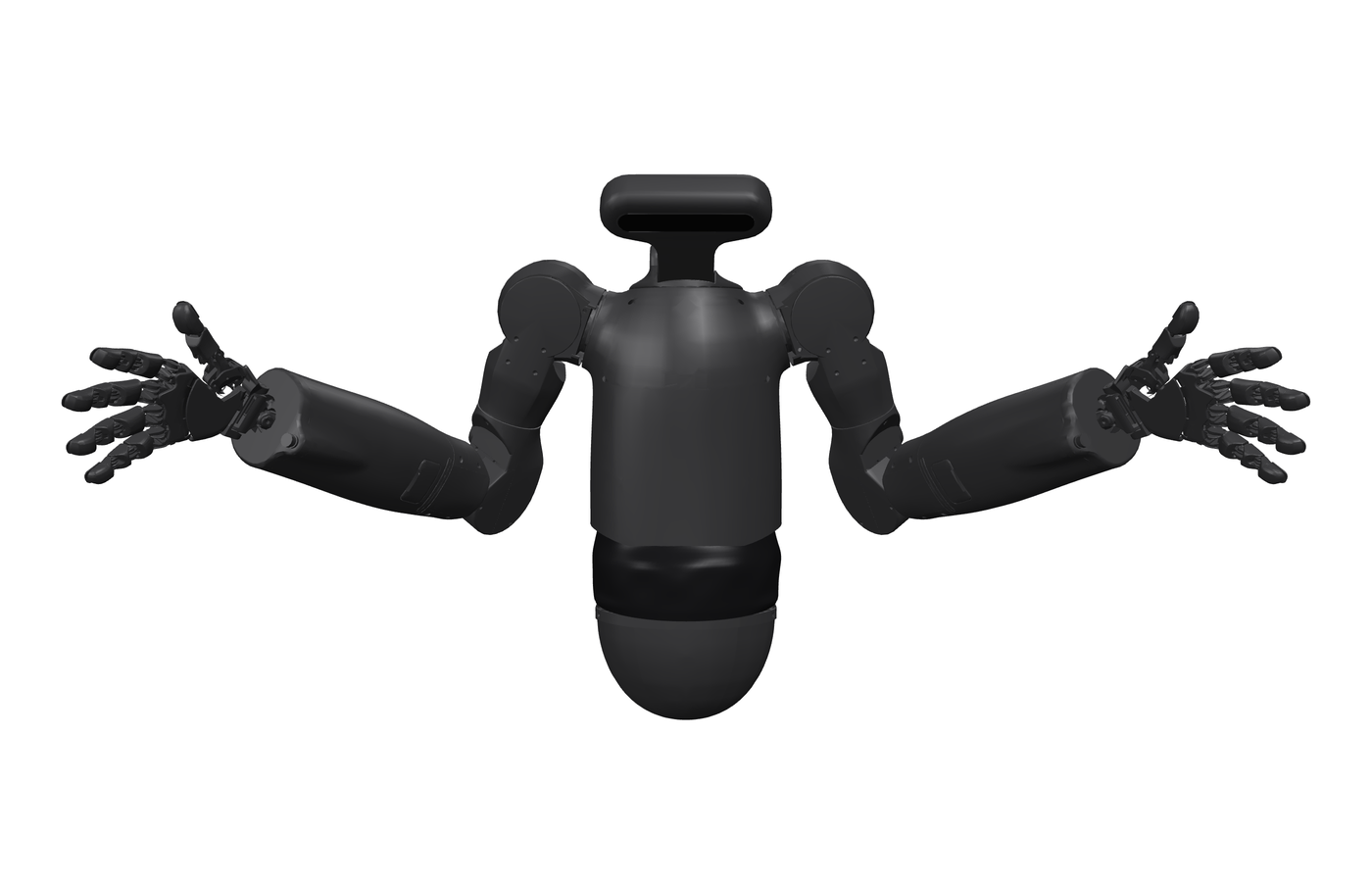}};
\node at (13,-20.4) {\Pone{} model};
\draw[card] (2,-24.2) rectangle (24,-29.5); \node at (13,-26.85) {\textbf{Predefined tools}};
\draw[Rust,line width=.9pt] (24.6,-14)--(27.5,-14)--(27.5,-26.85)--(24.6,-26.85);
\draw[go] (27.5,-17.5)--(31.6,-17.5);
\path[dark] (32,-5.5) rectangle (63,-29.5);
\node[text=white,font=\sffamily\bfseries\fontsize{10}{12}\selectfont] at (47.5,-8.3) {Codex};
\node[text=white!85!black] at (47.5,-11.4) {Writes and tests Python tools};
\draw[white!35!black] (34,-13.4)--(61,-13.4);
\node[anchor=north west,text=white,align=left,font=\ttfamily\fontsize{6.7}{8.7}\selectfont] at (34.2,-14.8) {\textcolor{PeachEdge}{def fk(q):}\\\ \ \ \ data.qpos[addr] = q\\\ \ \ \ mj.mj\_kinematics(model, data)\\\ \ \ \ mj.mj\_comPos(model, data)\\\ \ \ \ mj.mj\_camlight(model, data)\\\ \ \ \ \textcolor{PeachEdge}{return data}};
\draw[go] (63.8,-17.5)--(70.6,-17.5);
\filldraw[draw=PeachEdge,fill=white,rounded corners=2.5pt,line width=.6pt] (71,-5.5) rectangle (98,-29.5);
\begin{scope}\clip[rounded corners=2.5pt] (71,-5.5) rectangle (98,-29.5);\fill[Peach] (71,-5.5) rectangle (98,-11.3);\end{scope}
\node[text=Rust,font=\sffamily\bfseries\fontsize{8.6}{10}\selectfont] at (84.5,-8.4) {Agent workspace};
\node[anchor=west] at (73.5,-14.2) {\Pone{} model}; \draw[Hair] (73,-16.8)--(96,-16.8);
\node[anchor=west] at (73.5,-19.3) {Predefined tools}; \draw[Hair] (73,-21.8)--(96,-21.8);
\node[anchor=west] at (73.5,-24.3) {Custom tools}; \node[anchor=west,text=Soft,font=\ttfamily\fontsize{6.7}{8}\selectfont] at (73.5,-27.2) {grasp.py, vision.py};
% Execution
\draw[Hair,rounded corners=4pt,line width=.5pt] (0,0) rectangle (100,-80);
\node[text=Rust,font=\ttfamily\fontsize{7.6}{9}\selectfont] at (47.5,-34.6) {EXECUTION};
\node[anchor=east,text=Soft] at (98,-34.6) {Real robot};
\filldraw[draw=Hair,fill=Paper,rounded corners=3pt] (2,-37) rectangle (20,-77.5);
\node at (11,-39.3) {\textbf{Observations}};
\foreach \f/\y/\t in {head/-41.2/Head,left/-50.2/Left wrist,right/-61.2/Right wrist}{
 \node[anchor=north] (v\f) at (11,\y) {\LoopImg[width=.14\linewidth]{figures/can-\f.jpg}};
 \node[cam,anchor=south west] at (v\f.south west) {\t};}
\draw[card] (3.5,-72.6) rectangle (18.5,-76.3); \node at (11,-74.45) {57 joint angles};
\foreach \a/\b/\m in {-45.1/-43/23.4,-55.5/-45.6/25,-66.5/-48.2/26.6,-74.45/-50.8/28.2}\draw[go] (20.7,\a)--(\m,\a)--(\m,\b)--(31.6,\b);
\path[dark] (32,-37) rectangle (63,-59);
\node[text=white,font=\sffamily\bfseries\fontsize{10}{12}\selectfont] at (47.5,-40.2) {Codex};
\fill[Peach,rounded corners=2pt] (34,-42.8) rectangle (61,-47); \node[text=Rust] at (47.5,-44.9) {\textbf{Agent workspace}};
\node[text=white,align=center] at (47.5,-51) {Uses the saved tools to\\plan the next joint targets};
\node[text=white!75!black] at (47.5,-56.4) {Observe\quad Plan\quad\tikz[baseline=(m.base)]\node[fill=Signal,text=white,rounded corners=3.5pt,inner xsep=4pt,inner ysep=2.2pt](m){Move};};
\draw[card] (32,-63.4) rectangle (63,-70); \node[align=center,font=\rmfamily\fontsize{7.6}{9.2}\selectfont] at (47.5,-66.7) {``Open the bottom drawer, put the\\cola can inside, and close the drawer.''};
\draw[go] (47.5,-63.2)--(47.5,-59.6);
\draw[go] (63.8,-48)--(70.6,-48);
\node at (84.5,-38.3) {\textbf{\Pone}};
\node[anchor=north,draw=Ink,line width=1pt,rounded corners=1pt] (ext) at (84.5,-40.4) {\includegraphics[width=.268\linewidth]{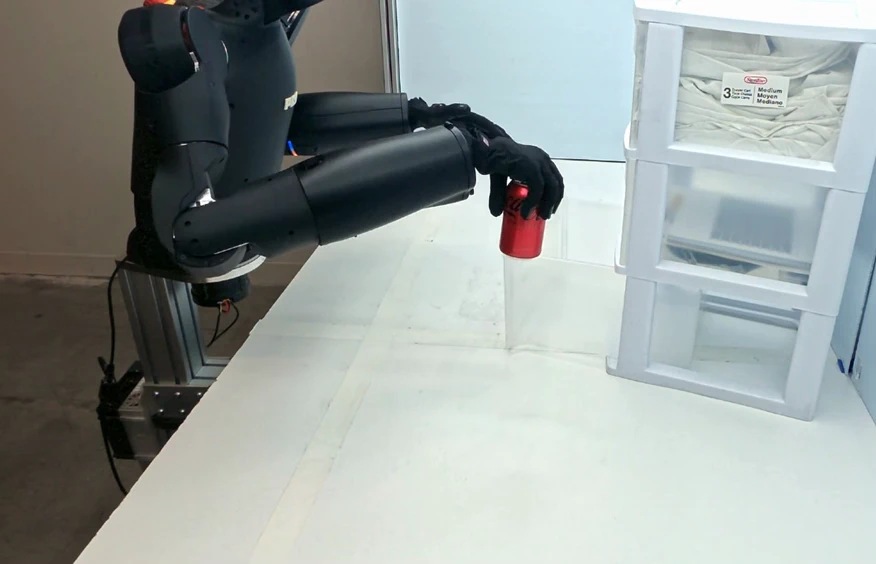}};
\node[text=Soft] at (84.5,-60) {External view, hidden from the agent};
\draw[-{Stealth[length=5pt,width=4.6pt]},Ink,line width=.9pt] (84.5,-62)--(84.5,-75.6)--(20.7,-75.6);
\node[fill=Ink!92,text=white,rounded corners=2.5pt,inner xsep=6pt,inner ysep=3.5pt] at (68,-75.6) {\textbf{Feedback}};
\end{tikzpicture}

%% file: figures/rig.tex
\begin{tikzpicture}[x=\linewidth/1468,y=-\linewidth/1468,every node/.style={inner sep=0pt,outer sep=0pt}]
\node[anchor=north west] at (0,0) {\includegraphics[width=.7766\linewidth]{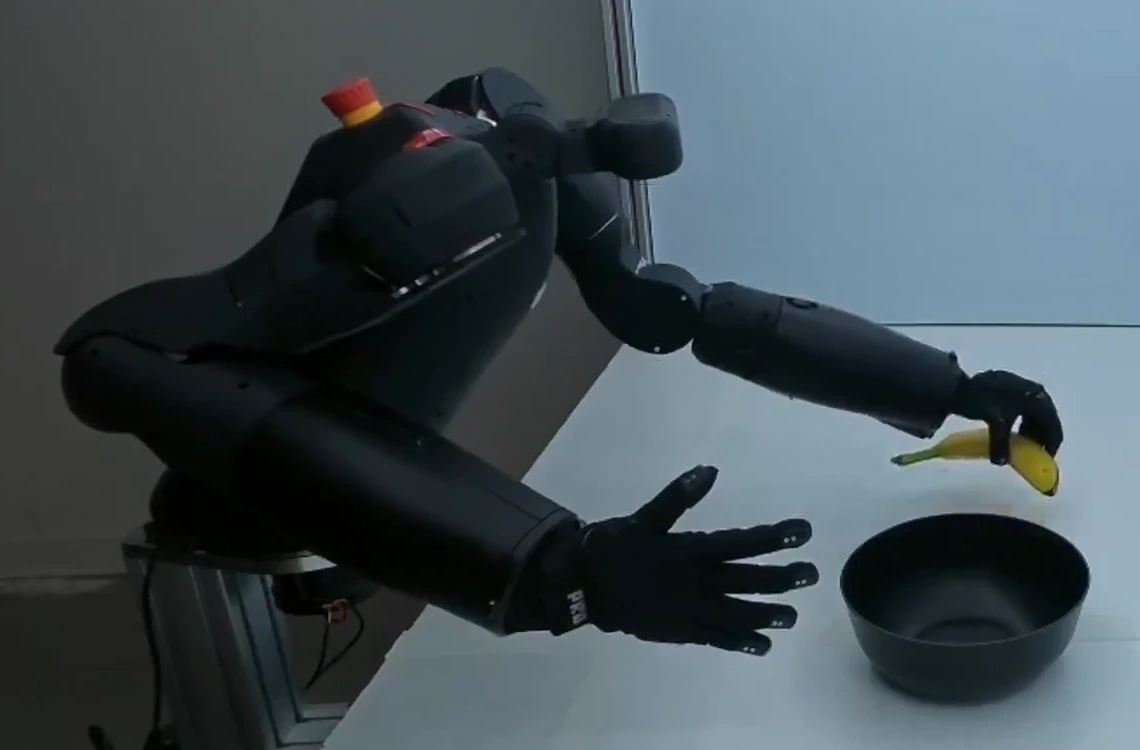}};
\foreach \f/\y/\t in {head/122/Head camera,left/373/Left wrist,right/637/Right wrist}{
  \node[anchor=west] (\f) at (1168,\y) {\LoopImg[width=.2044\linewidth]{figures/rig-\f.jpg}};
  \node[anchor=north west,fill=black,fill opacity=.62,text opacity=1,text=white,font=\sffamily\fontsize{7}{8}\selectfont,inner sep=2.5pt] at (\f.north west) {\t};}
\begin{scope}[Signal,line width=1.1pt]
\draw (655,146)--(850,146)--(920,122)--(1168,122);
\draw (916,378)--(1000,378)--(1050,373)--(1168,373);
\draw (487,598)--(560,683)--(1100,683)--(1144,639)--(1168,639);
\foreach \p in {(655,146),(916,378),(487,598)}\filldraw[draw=white,line width=.7pt] \p circle[radius=2.6pt];
\end{scope}
\end{tikzpicture}

%% file: figures/action.tex
\begin{tikzpicture}[x=.86\linewidth/87,y=.36cm]
\foreach \i/\n in {0/Reach,1/Align,2/Close,3/Lift,4/Transfer,5/Release}{
  \node[anchor=south,inner sep=0pt] at ({14.5*\i+7.25},2.15) {\LoopImg[width=.138\linewidth]{figures/pose-crop-\i.jpg}};}
\foreach \i/\n/\w in {0/Reach/15,1/Align/15,2/Close/15,3/Lift/15,4/Transfer/15,5/Release/12}{
  \draw[Rust,line width=1pt] ({15*\i+.3},.35)--({15*\i+\w-.3},.35);
  \node[anchor=base,font=\sffamily\fontsize{7.6}{9}\selectfont] at ({15*\i+\w/2},.85) {\number\numexpr\i+1\relax~\n};}
\foreach \g/\n [count=\r from 0] in {Waist/3,Right arm/5,Right wrist/2,Right hand/20,Left arm/5,Left wrist/2,Left hand/20}{
  \fill[TealLow] (0,-\r) rectangle (87,-\r-.82);
  \node[anchor=east,font=\sffamily\fontsize{7.6}{9}\selectfont] at (-1,-\r-.41) {\g~\textcolor{Soft}{\n}};}
\input{figures/activity.tex}
\foreach \i in {15,30,...,75}\draw[white,line width=1.1pt] (\i,0)--(\i,-7);
\end{tikzpicture}

%% file: figures/lime.tex
\begin{minipage}{\linewidth}
\foreach \i/\t in {0/1.4 s: first grasp,1/2.1 s: Check 1 stops the movement,2/4.1 s: Check 2 continues,3/6.4 s: lime released}{%
\begin{minipage}[t]{.2465\linewidth}{\sffamily\fontsize{7}{8.5}\selectfont\strut\t\par}\vspace{1.5pt}\LoopImg[width=\linewidth]{figures/lime-\i.jpg}\end{minipage}\ifnum\i<3\hfill\fi}
\par\vspace{7pt}
\begin{tikzpicture}
\begin{axis}[width=\linewidth,height=4.4cm,xmin=0,xmax=6.67,ymin=0,ymax=165,xlabel={Time (s)},ylabel={Fingertip gap (mm)},
 font=\sffamily\footnotesize,axis x line*=bottom,axis y line*=left,axis line style={Hair},tick style={Hair},ytick={0,44,75,150},xtick={0,1,...,6},label style={color=Soft},ticklabel style={/pgf/number format/assume math mode=true},clip=false]
\addplot[Signal,dashed,line width=.8pt,domain=0:6.67,samples=2]{44};
\addplot[Ink,line width=1.1pt] table {figures/gap.dat};
\addplot[only marks,mark=*,mark size=2.6pt,mark options={draw=white,fill=Rust,line width=.8pt}] coordinates {(2.0667,32.51)(4.0667,75.27)};
\node[anchor=north,Rust] at (axis cs:2.0667,28) {\textbf{Check 1: 32.5 mm}};
\node[anchor=south,Rust] at (axis cs:4.3,80) {\textbf{Check 2: 75.3 mm}};
\node[anchor=south east,Soft] at (axis cs:6.67,4) {Below 44 mm: probably empty};
\end{axis}
\end{tikzpicture}
\end{minipage}